\pdfoutput=1  %

\documentclass[10pt,twocolumn,letterpaper]{article}

\usepackage[pagenumbers]{cvpr}

\usepackage{multirow}
\usepackage{colortbl}
\newcommand{\oursrow}{\rowcolor{gray!12}}   %
\newcommand{\speedup}[1]{{\scriptsize\color{green!55!black}\textbf{(#1$\pmb{\times}$)}}}   %
\newcommand{\cmark}{\checkmark}
\newcommand{\xmark}{$\times$}

\makeatletter
\@ifpackageloaded{lineno}{%
  \IfFormatAtLeastTF{2025-06-01}{%
    \RemoveFromHook{build/column/before}[lineno]%
    \AddToHook{build/column/before}{%
      \ifvoid\@cclv\else
        \setbox\@cclv\vbox{%
          \boxmaxdepth\@maxdepth
          \protected@write\@auxout{}{%
            \string\def\string\@LN@column{\if@firstcolumn1\else2\fi}}%
          \unvbox\@cclv}%
      \fi}%
  }{}%
}{}
\makeatother

\definecolor{cvprblue}{rgb}{0.21,0.49,0.74}
\usepackage[pagebackref,breaklinks,colorlinks,allcolors=cvprblue]{hyperref}

\def\confName{CVPR}
\def\confYear{2027}

\title{Accurate Rounding Needn’t Be Slow: FastRound for Post-Training Quantization of Vision Transformers}

\author{Le Su$^{1}$\qquad Zhi Jin$^{1,2,3}$\thanks{Corresponding author.}\\
{\small $^{1}$School of Intelligent Systems Engineering, Shenzhen Campus of Sun Yat-sen University, Shenzhen, China}\\
{\small $^{2}$Guangdong Provincial Key Laboratory of Fire Science and Intelligent Emergency Technology, Shenzhen, China}\\
{\small $^{3}$Guangdong Provincial Key Laboratory of Robotics and Digital Intelligent Manufacturing Technology, Guangzhou, China}\\
{\tt\small sule@mail2.sysu.edu.cn, jinzh26@mail.sysu.edu.cn}
}

\hypersetup{pdftitle={Accurate Rounding Needn't Be Slow: FastRound for Post-Training Quantization of Vision Transformers}, pdfauthor={Le Su, Zhi Jin}, pdfsubject={}, pdfkeywords={}}

\begin{document}
\maketitle
\begin{abstract}
Rounding-based reconstruction methods achieve state-of-the-art accuracy in low-bit Post-Training Quantization (PTQ) of Vision Transformers (ViTs). However, these methods typically rely on AdaRound-style optimization with 20k iterations, resulting in reconstruction times of 52.0--282.0 mins per ViT on average. This cost further recurs across bit-widths, hardware platforms, and model updates. We propose FastRound, which replaces AdaRound-style optimization in existing reconstruction frameworks with sign-based rounding optimization, reducing the number of iterations by 20$\times$. However, under this reduced iteration budget, the rounding variables struggle to find suitable integer codes when the quantization scale is shared within each output channel.
We therefore propose Absorption-Aware Rank-1 Scale Learning (ARSL), which factorizes element-wise weight scales into input- and output-channel factors. The former is absorbed into the activations to retain Integer General Matrix Multiplication (INT-GEMM) execution, and both factors are learned along the absorbed path. To reduce the memory-bound overhead around INT-GEMM, we further develop a dedicated 4-bit GEMM kernel with fused epilogues and shared-memory scale broadcasting. Integrated into up to six reconstruction frameworks, FastRound accelerates reconstruction by 13.5--21.3$\times$ on ImageNet and 6.8--18.9$\times$ on COCO while maintaining comparable accuracy. Moreover, the designed kernel achieves an average speedup of 7.64$\times$ over 32-bit floating-point (FP32) inference. The code will be made available upon publication.
\end{abstract}
    
\section{Introduction}
\label{sec:intro}
Vision Transformers (ViTs)~\cite{dosovitskiy2021vit,touvron2021deit,liu2021swin} have become the backbone of choice for vision tasks~\cite{qiu2023mbtaylorformer,wu2026gradient,he2024lmf,zhai2022scaling,li2022mvitv2,su2024croi}, yet their heavy computation and memory footprint hinder practical deployment. Consequently, researchers have increasingly focused on ViT compression techniques, such as knowledge distillation, pruning, and quantization. Knowledge distillation trains a compact student model by transferring knowledge from a large teacher model, while pruning removes redundant weights, attention heads, or channels. Unlike distillation and pruning, quantization directly lowers the precision of weights and activations without altering the network architecture. As a result, quantization serves as a hardware-friendly technique that reduces model size and accelerates inference with low-bit integer arithmetic.

\begin{figure}[!t]
  \centering
  \includegraphics[width=\linewidth]{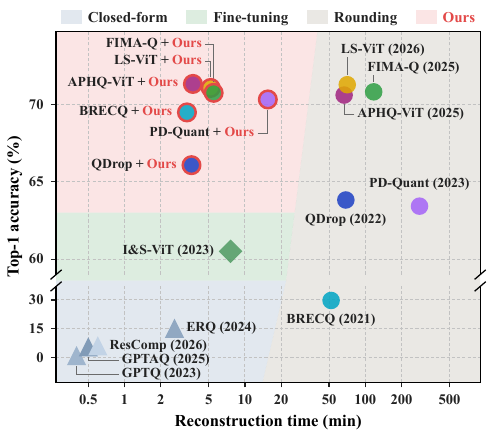}
  \caption{Average W3A3 Top-1 accuracy of seven ViTs on ImageNet versus reconstruction time, including closed-form, fine-tuning-based, and rounding-based methods and our proposed FastRound.}
  \label{fig:teaser}
\end{figure}

According to the quantization stage, existing methods can be categorized into Quantization-Aware Training (QAT)~\cite{jacob2018quantization,esser2020lsq,li2022qvit,liu2023ofq} and Post-Training Quantization (PTQ)~\cite{nagel2020adaround,li2021brecq,liu2021ptqvit,yuan2022ptq4vit}. QAT simulates quantization during training, so that the network learns to compensate for the quantization error through the training loss. However, minimizing the quantization error during training may compromise the original task, and QAT requires costly retraining on the full training set. In contrast, PTQ is a low-cost technique widely adopted for large models~\cite{lin2026dllmquant}, since it quantizes a pretrained model with only a small calibration set~\cite{zhang2025selectq,shang2024contrastive} without retraining. Therefore, PTQ has become a practical and promising solution for ViT compression.

In PTQ for ViTs, the major challenge lies in their distinctive activation distributions~\cite{liu2023noisyquant}, such as power-law post-Softmax attention, asymmetric post-GELU activations, and severe inter-channel variation after LayerNorm. Early methods therefore design dedicated quantizers for these distributions, \eg, twin uniform quantization~\cite{yuan2022ptq4vit}, scale reparameterization~\cite{li2023repqvit}, instance-aware group quantization~\cite{moon2024igqvit}, and adaptive logarithmic quantization~\cite{wu2024adalog}. Since these calibration-only methods mainly focus on calibrating the quantizer parameters, their performance degrades as the bit-width decreases, and some methods even collapse. 
To push towards lower bit-widths, reconstruction-based methods further optimize the quantized weights to preserve the output of each layer or block, and differ in how this optimization is performed. 
Among them, closed-form methods~\cite{li2025gptaq,li2026rescomp,su2026marr,fu2025qwt}, such as GPTQ~\cite{frantar2023gptq} and ViT counterpart ERQ~\cite{zhong2024erq}, compute the weight update analytically in a single pass, which is insufficient to compensate for the large quantization error at low bit-widths. 
Instead, fine-tuning-based methods directly update the weights by gradient descent, such as I\&S-ViT~\cite{zhong2023isvit} with a three-stage optimization strategy and the concurrent GLF-Q~\cite{sun2026glfq} with a global-local feature alignment objective. 
Alternatively, rounding-based methods, pioneered by AdaRound~\cite{nagel2020adaround}, keep the weights fixed and only learn the rounding direction of each weight by back-propagating the reconstruction loss. Built upon block-wise reconstruction~\cite{li2021brecq,wei2022qdrop,liu2023pdquant}, recent rounding-based methods for ViTs further introduce better-informed objectives based on Hessian approximations~\cite{wu2025aphqvit,hwang2026lsvit} or Fisher information~\cite{wu2025fimaq}, achieving state-of-the-art accuracy in low-bit.

Despite their superior accuracy, rounding-based methods suffer from a long reconstruction time. As shown in Fig.~\ref{fig:teaser}, their average reconstruction time over seven ViTs ranges from 52.0~mins (BRECQ~\cite{li2021brecq}) to 282.0~mins (PD-Quant~\cite{liu2023pdquant}), since AdaRound relies on a long annealing schedule with 20k iterations. Although reconstruction is performed offline, this cost is repeatedly incurred across bit-widths, hardware platforms, model updates, and hyper-parameter tuning, undermining the low-cost advantage of PTQ~\cite{fu2025qwt}. Nevertheless, existing rounding-based methods mainly focus on designing better reconstruction objectives and leave the AdaRound-style optimization unchanged. As a result, their reconstruction time remains dominated by the AdaRound annealing schedule, which takes 20k iterations.

In this paper, we propose \textbf{FastRound}, which accelerates rounding reconstruction for low-bit ViT PTQ. Inspired by SignRound~\cite{cheng2024signround}, which drives rounding variables into the rounding-flipping region rather than to precise values, we replace the AdaRound-style optimization with sign-based optimization. Since the rounding variables only need to fall into this region, we adopt fixed-step Signed Gradient Descent (SignSGD)~\cite{bernstein2018signsgd} to learn the coarse values in only 1k iterations. However, with only 1/20 of the iterations, the weights struggle to reach suitable integer values on the shared grid within each output channel. To address this, we propose to apply element-wise weight scales, which adapt the grid to each weight and improve the accuracy. Nevertheless, these scales vary along the contraction (\ie, input-channel) dimension and are thus incompatible with Integer General Matrix Multiplication (INT-GEMM)~\cite{xiao2023smoothquant,lin2025qserve}. We therefore propose Absorption-Aware Rank-1 Scale Learning (ARSL), which factorizes the element-wise scales into an output-channel factor and an input-channel factor absorbed into the activations before quantization. Since activation quantization may distort the scales realized by this absorption, ARSL learns both factors jointly with the rounding variables along this deployed path. In this way, FastRound maintains the accuracy of 20k-iteration reconstruction with much less time, as shown in Fig.~\ref{fig:teaser}. Moreover, since memory-bound operations around INT-GEMM, such as dequantization, dominate the inference latency, we develop a 4-bit weights and activations (W4A4) GEMM kernel that fuses them into the epilogue, halving the latency of 16-bit floating-point (FP16) inference.

Our main contributions are summarized as follows.
\begin{itemize}
\item We propose \textbf{FastRound}, a fast rounding reconstruction method for low-bit ViT PTQ, which replaces the rounding optimization of existing frameworks and accelerates their reconstruction by up to 21.3$\times$.
\item We propose ARSL, which enables element-wise quantization grids while remaining compatible with standard INT-GEMM by absorbing the input-channel factor into the activations during reconstruction.
\item We develop a dedicated W4A4 GEMM kernel with an average speedup of 7.64$\times$ over FP32 inference, and validate FastRound across six reconstruction-based frameworks on ImageNet and COCO.
\end{itemize}

\section{Related Work}
\label{sec:related}

\begin{figure*}[!t]
  \centering
  \includegraphics[width=0.90\textwidth]{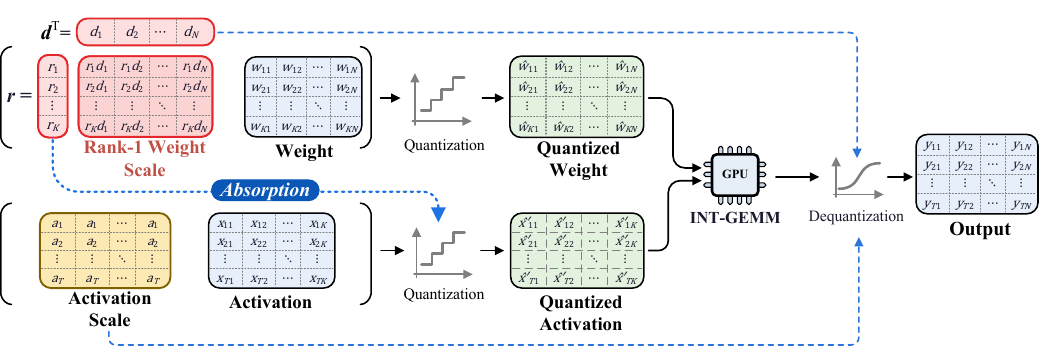}
  \caption{Overview of Absorption-Aware Rank-1 Scale Learning (ARSL).}
  \label{fig:arsl}
\end{figure*}

\subsection{Quantization Scale Learning}
Learnable quantization scales are widely adopted in PTQ~\cite{lee2025lrq}, yet they are typically shared per tensor or per channel, leaving the grid fixed along the input dimension. FlexRound~\cite{lee2023flexround} learns an element-wise scale for each weight, and LRQ~\cite{lee2025lrq} replaces it with a low-rank scaling matrix complemented by row and column vectors. In both methods, the scales only act inside the rounding function, while dequantization still relies on a shared grid. SINQ~\cite{muller2026sinq}, D²Quant~\cite{yan2026d2quant}, and the concurrent DualQuant~\cite{salmani2026dualquant} apply row and column scales to both quantization and dequantization, and absorb the column scales into the preceding layer or the activations. Equivalent transformation methods~\cite{xiao2023smoothquant,lin2024awq,li2023repqvit} similarly migrate channel-wise scales between weights and activations to balance their quantization difficulty. OmniQuant~\cite{shao2024omniquant} further learns such scales through block-wise reconstruction. ARSL shares this factorized and absorbable form, yet it differs in two aspects. First, these methods keep rounding-to-nearest, whereas ARSL learns the scales jointly with the rounding variables. Its rank-1 scales thus extend the grid on which each rounding decision is made. Second, both factors are learned along the deployed path, rather than computed from weight or activation statistics~\cite{muller2026sinq,salmani2026dualquant,xiao2023smoothquant}.

\subsection{Efficient Low-Bit Inference}
Practical speedups require the quantized format to match efficient integer kernels. SmoothQuant~\cite{xiao2023smoothquant} applies per-token and per-channel scales in the GEMM epilogue for 8-bit weights and activations (W8A8) inference, and recent LLM systems~\cite{zhao2024atom,ashkboos2024quarot,sun2025flatquant} further exploit 4-bit integer (INT4) Tensor Cores for W4A4 inference. However, scales varying along the contraction dimension, such as group-wise scales, require dequantizing partial sums inside the main loop and incur significant overhead~\cite{lin2025qserve}. For ViTs, efficient integer inference has mainly been realized with QAT~\cite{li2023ivit,dong2023packqvit}, while most PTQ methods are evaluated only with simulated quantization. Since existing W4A4 kernels are tailored to neither ViTs nor ARSL, we develop a dedicated CUTLASS-based kernel.

\section{Method}
\label{sec:method}
In this section, we first present the sign-based rounding optimization of FastRound (\cref{sec:fastround}). Then, we introduce ARSL for INT-GEMM-compatible element-wise scales (\cref{sec:rank1}) and a dedicated INT4 GEMM kernel for efficient inference (\cref{sec:kernel}).
\subsection{FastRound}
\label{sec:fastround}

Existing rounding-based methods~\cite{nagel2020adaround} reduce the block reconstruction error by optimizing a soft rounding relaxation with an annealing schedule, which takes 20k-iterations Adam~\cite{kingma2015adam} optimizer and thus leads to a long reconstruction time. For example, PD-Quant~\cite{liu2023pdquant} has an average reconstruction time of 282.0~mins over seven ViTs. To accelerate the reconstruction, we propose FastRound, which employs a lightweight sign-based optimization in rounding-based methods while keeping their reconstruction losses unchanged.

Let $\boldsymbol{W}\in\mathbb{R}^{K\times N}$ with elements $w_{k,n}$ and $\boldsymbol{X}\in\mathbb{R}^{T\times K}$ with elements $x_{t,k}$ denote the weights and input activations of a linear layer, where $K$, $N$, and $T$ are the input channels, output channels, and numbers of tokens, respectively. The weights are quantized following SignRound~\cite{cheng2024signround}, and the activations are quantized per token, where the zero points are omitted for brevity since they only introduce correction terms applied after the integer accumulation:
\begin{align}
  \hat{w}_{k,n} &= \operatorname{clip}\left(\left\lfloor \frac{w_{k,n}}{s_n} + v_{k,n} \right\rceil\right), &
  \tilde{w}_{k,n} &= s_n\hat{w}_{k,n}, \label{eq:weight_quant} \\
  \hat{x}_{t,k} &= \operatorname{clip}\left(\left\lfloor \frac{x_{t,k}}{a_t} \right\rceil\right), &
  \tilde{x}_{t,k} &= a_t\hat{x}_{t,k}, \label{eq:act_quant}
\end{align}
where $\lfloor\cdot\rceil$ denotes rounding to the nearest integer, and $\operatorname{clip}(\cdot)$ truncates the values outside the integer range of the target bit-width. In Eqs.~\eqref{eq:weight_quant} and~\eqref{eq:act_quant}, the left equations quantize $w_{k,n}$ and $x_{t,k}$ into the integer codes $\hat{w}_{k,n}$ and $\hat{x}_{t,k}$, while the right equations dequantize them back to $\tilde{w}_{k,n}$ and $\tilde{x}_{t,k}$. The learnable quantizer parameters include the rounding variable $v_{k,n}\in[-0.5, 0.5]$, the weight scale $s_n$ of the $n$-th output channel, and the activation scale $a_t$ of the $t$-th token.
The rounding variable $v_{k,n}$ and the scale $s_n$ jointly determine the quantized value of each weight. Since only the rounding threshold matters, the optimal $v_{k,n}$ lies in a region rather than at a precise point~\cite{cheng2024signround}. We therefore optimize these quantizer parameters with SignSGD~\cite{bernstein2018signsgd}, whose fixed-step updates along the gradient sign of the reconstruction loss $\mathcal{L}_{\mathrm{rec}}$ traverse their bounded ranges within 1k iterations. The gradient through the rounding function is approximated by the Straight-Through Estimator (STE)~\cite{bengio2013ste}.

With only 1k iterations, this sign-based optimization enables fast reconstruction, yet it may struggle to find suitable values for the weights with a scale $s_n$ shared within each output channel. To help the weights fall onto suitable integer values with a more flexible quantization grid, FastRound extends the channel-wise scale $s_n$ to an element-wise scale $s_{k,n}$:
\begin{equation}
  \hat{w}_{k,n} = \operatorname{clip}\left(\left\lfloor \frac{w_{k,n}}{s_{k,n}} + v_{k,n} \right\rceil\right), \quad
  \tilde{w}_{k,n} = s_{k,n}\hat{w}_{k,n},
  \label{eq:elem_quant}
\end{equation}
where $v_{k,n}$ determines the integer code and $s_{k,n}$ adapts the quantization grid to each weight, both of which are jointly optimized by SignSGD. With \cref{eq:act_quant,eq:elem_quant}, each element $y_{t,n}$ of the layer output $\boldsymbol{Y} = \boldsymbol{X}\boldsymbol{W} \in \mathbb{R}^{T\times N}$ is computed as
\begin{equation}
  \begin{aligned}
    y_{t,n} &= \sum_{k=1}^{K} x_{t,k} w_{k,n} \approx \sum_{k=1}^{K} \tilde{x}_{t,k}\tilde{w}_{k,n} \\
    &= a_t \sum_{k=1}^{K} \hat{x}_{t,k}\hat{w}_{k,n} s_{k,n}.
  \end{aligned}
  \label{eq:linear}
\end{equation}
For efficient inference, the summation should involve only integer codes, so that it can be executed as an INT-GEMM on low-bit integer compute units, with the scales applied to its output~\cite{xiao2023smoothquant,lin2025qserve}. In Eq.~\eqref{eq:linear}, the per-token scale $a_t$ and a channel-wise scale $s_n$ are independent of the contraction dimension $k$, and can thus be moved outside the summation. In contrast, $s_{k,n}$ depends on $k$ and has to remain inside it, which prevents INT-GEMM execution. Thus, we address this issue in \cref{sec:rank1}.

\subsection{Absorption-Aware Rank-1 Scale Learning}
\label{sec:rank1}
As shown in Fig.~\ref{fig:arsl}, we propose ARSL. The element-wise scales $s_{k,n}$ of a weight matrix form a scale matrix $\boldsymbol{S}\in\mathbb{R}_{+}^{K\times N}$, which is factorized into an input-channel factor $\boldsymbol{r}$ and an output-channel factor $\boldsymbol{d}$. This rank-1 factorization process can be expressed as:
\begin{equation}
  \boldsymbol{S} = \boldsymbol{r}\boldsymbol{d}^{\top}
    = \begin{bmatrix}
        r_1d_1 & r_1d_2 & \cdots & r_1d_N \\
        r_2d_1 & r_2d_2 & \cdots & r_2d_N \\
        \vdots & \vdots & \ddots & \vdots \\
        r_Kd_1 & r_Kd_2 & \cdots & r_Kd_N
      \end{bmatrix},
  \label{eq:rank1}
\end{equation}
where $\boldsymbol{r}\in\mathbb{R}_{+}^{K}$ and $\boldsymbol{d}\in\mathbb{R}_{+}^{N}$ are learnable, each element satisfies $s_{k,n}=r_kd_n$, and $d_n$ takes the place of the channel-wise scale $s_n$. With \cref{eq:rank1}, \cref{eq:linear} can be rewritten as
\begin{equation}
  \begin{aligned}
    a_t\sum_{k=1}^{K}\hat{x}_{t,k}\hat{w}_{k,n}s_{k,n}
    &= a_td_n\sum_{k=1}^{K}\left(\hat{x}_{t,k}r_k\right)\hat{w}_{k,n} \\
    &\approx a_td_n\sum_{k=1}^{K}\hat{x}'_{t,k}\hat{w}_{k,n},
  \end{aligned}
  \label{eq:absorb}
\end{equation}
where the input-channel factor $r_k$ is migrated from the weights to the activations, and $\hat{x}'_{t,k}$ is the integer code obtained by quantizing the absorbed activation $x_{t,k}r_k$ as in \cref{eq:act_quant}:
\begin{equation}
  \hat{x}'_{t,k} = \operatorname{clip}\left(\left\lfloor \frac{x_{t,k}r_k}{a_t} \right\rceil\right).
  \label{eq:absorb_act}
\end{equation}
In this way, ARSL not only provides more flexible quantization grids through element-wise scales, but also enables INT-GEMM execution with purely integer summation in \cref{eq:absorb}.

Notably, the approximation in \cref{eq:absorb} does not strictly hold, since the clipping in \cref{eq:absorb_act}, together with rounding, partially discards the scaling introduced by $r_k$. For example, the activation channels amplified by $r_k$ are more likely to be clipped, and the lost information is unrecoverable by $d_n$ after the accumulation. Consequently, if the rank-1 scales are learned on the weights and $\boldsymbol{r}$ is absorbed only after reconstruction, the integer codes of the activations are perturbed in a way that the quantized weights are not adapted to. We therefore propose Absorption-Aware Training (AAT), which applies \cref{eq:absorb,eq:absorb_act} in the forward pass throughout reconstruction, so that the reconstruction loss is computed along the deployed path. Under AAT, the rank-1 factors $\boldsymbol{r}$ and $\boldsymbol{d}$ are learned jointly with the rounding variables and the activation scales by SignSGD. 

\begin{table}[t]
\centering
\caption{Latency breakdown (\%) of the W4A4 ViTs with the plain INT4 GEMM on an RTX A6000 GPU.}
\label{tab:breakdown}
\footnotesize
\setlength{\tabcolsep}{5pt}
\begin{tabular}{lcccc}
\toprule
Operation & DeiT-T & ViT-B & Swin-B & Avg. \\
\midrule
INT4 GEMM & 22.1 & 25.6 & 21.4 & 23.3 \\
\midrule
Dequantization & 28.8 & 26.3 & 26.6 & 27.3 \\
Bias addition & 17.7 & 15.5 & 15.7 & 16.3 \\
Residual addition & 5.8 & 5.0 & 2.5 & 4.6 \\
GELU & 7.5 & 6.7 & 6.7 & 7.0 \\
Quantization & 9.8 & 13.5 & 10.4 & 11.2 \\
\midrule
Attention & 5.2 & 4.3 & 8.9 & 5.9 \\
Others & 3.1 & 3.1 & 7.7 & 4.5 \\
\bottomrule
\end{tabular}
\end{table}

\subsection{Efficient INT-GEMM Kernel}
\label{sec:kernel}

\begin{table*}[!t]
\centering
\caption{Top-1 accuracy (\%) and average reconstruction time (min) of different PTQ methods on ImageNet. The best and second-best results are marked in bold and underlined, respectively.}
\label{tab:imagenet}
\small
\setlength{\tabcolsep}{4.3pt}
\begin{tabular}{cclcccccccc}
\toprule
W/A & \multicolumn{2}{c}{Method} & \begin{tabular}[c]{@{}c@{}}Reconstruction\\Time (min)\end{tabular} & ViT-S & ViT-B & DeiT-T & DeiT-S & DeiT-B & Swin-S & Swin-B \\
\midrule
32/32 & \multicolumn{2}{c}{Full-Precision} & -- & 81.39 & 85.10 & 72.21 & 79.85 & 81.80 & 83.23 & 85.27 \\
\midrule
 & \multirow{3}{60pt}{\centering Calibration-\\only} & PTQ4ViT~\cite{yuan2022ptq4vit} & -- & 1.10 & 0.59 & 2.91 & 0.76 & 29.37 & 15.86 & 0.13 \\
 & & RepQ-ViT~\cite{li2023repqvit} & -- & 0.43 & 0.22 & 1.13 & 5.05 & 7.31 & 1.43 & 1.66 \\
 & & AdaLog~\cite{wu2024adalog} & -- & 14.21 & 34.68 & 29.34 & 22.11 & 59.98 & 64.62 & 69.28 \\
\cmidrule(l){2-11}
 & \multirow{5}{60pt}{\centering Lightweight\\reconstruction} & ERQ~\cite{zhong2024erq} & 2.6 & 2.46 & 3.25 & 5.60 & 24.52 & 34.78 & 13.59 & 22.38 \\
 & & I\&S-ViT~\cite{zhong2023isvit} & 7.6 & 45.03 & 70.67 & 40.44 & 55.82 & 72.93 & 68.69 & 69.96 \\
 & & GPTQ~\cite{frantar2023gptq} & 0.4 & 0.47 & 0.17 & 2.41 & 0.83 & 0.85 & 0.71 & 0.91 \\
 & & GPTAQ~\cite{li2025gptaq} & 0.5 & 3.16 & 0.48 & 5.74 & 6.38 & 3.84 & 6.33 & 12.35 \\
 & & ResComp~\cite{li2026rescomp} & 0.6 & 3.21 & 0.48 & 5.53 & 7.92 & 4.26 & 6.51 & 14.18 \\
\cmidrule(l){2-11}
 & & BRECQ~\cite{li2021brecq} & 52.0 & 13.73 & 6.08 & 27.17 & 36.20 & 54.20 & 47.97 & 22.47 \\
\oursrow \cellcolor{white} & \cellcolor{white} & \textbf{BRECQ}~\cite{li2021brecq} \textbf{+ Ours} & 3.3 \speedup{15.8} & 57.14 & 76.76 & 52.66 & 67.77 & 75.72 & 77.11 & \underline{79.20} \\
 & & PD-Quant~\cite{liu2023pdquant} & 282.0 & 46.89 & 70.40 & 49.49 & 58.24 & 71.59 & 72.45 & 74.90 \\
\oursrow \cellcolor{white} & \cellcolor{white} & \textbf{PD-Quant}~\cite{liu2023pdquant} \textbf{+ Ours} & 15.5 \speedup{18.2} & 61.42 & 76.72 & 54.84 & 69.37 & 75.19 & 76.41 & 78.28 \\
 & & QDrop~\cite{wei2022qdrop} & 68.9 & 49.92 & 71.25 & 47.84 & 56.71 & 71.96 & 73.07 & 76.00 \\
\oursrow \cellcolor{white} & \cellcolor{white} & \textbf{QDrop}~\cite{wei2022qdrop} \textbf{+ Ours} & 3.6 \speedup{19.1} & 52.51 & 76.65 & 51.70 & 60.89 & 69.66 & 74.80 & 76.29 \\
 & & FIMA-Q~\cite{wu2025fimaq} & 117.4 & 62.67 & 77.13 & \underline{55.36} & 69.11 & 76.44 & 76.54 & 78.42 \\
\oursrow \cellcolor{white} & \cellcolor{white} & \textbf{FIMA-Q}~\cite{wu2025fimaq} \textbf{+ Ours} & 5.5 \speedup{21.3} & 62.15 & 76.95 & 54.19 & 69.14 & 76.91 & \textbf{77.31} & 78.58 \\
 & & APHQ-ViT~\cite{wu2025aphqvit} & 66.7 & \textbf{63.89} & 76.24 & 55.33 & 68.58 & 76.43 & 75.91 & 77.84 \\
\oursrow \cellcolor{white} & \cellcolor{white} & \textbf{APHQ-ViT}~\cite{wu2025aphqvit} \textbf{+ Ours} & 3.7 \speedup{18.0} & 63.50 & 76.79 & \textbf{56.30} & \textbf{70.24} & \textbf{77.15} & 76.51 & 78.76 \\
 & & LS-ViT~\cite{hwang2026lsvit} & 70.8 & \underline{63.82} & \textbf{77.47} & 55.33 & 69.37 & 76.44 & 77.25 & \textbf{79.22} \\
\oursrow \cellcolor{white}\multirow{-20}{*}[4pt]{3/3} & \cellcolor{white}\multirow{-12}{60pt}{\centering Rounding-based\\reconstruction} & \textbf{LS-ViT}~\cite{hwang2026lsvit} \textbf{+ Ours} & 5.2 \speedup{13.6} & 62.84 & \underline{77.25} & 54.27 & \underline{69.59} & \underline{77.05} & \underline{77.26} & 79.19 \\
\midrule
 & \multirow{5}{60pt}{\centering Calibration-\\only} & PTQ4ViT~\cite{yuan2022ptq4vit} & -- & 41.83 & 59.49 & 38.03 & 23.39 & 54.84 & 68.23 & 75.60 \\
 & & APQ-ViT~\cite{ding2022apqvit} & -- & 47.95 & 41.41 & 47.94 & 43.55 & 67.48 & 77.15 & 76.48 \\
 & & RepQ-ViT~\cite{li2023repqvit} & -- & 64.84 & 72.20 & 57.73 & 69.32 & 75.90 & 79.87 & 69.19 \\
 & & IGQ-ViT~\cite{moon2024igqvit} & -- & 73.61 & 79.32 & 62.45 & 74.66 & 79.23 & 80.98 & 83.14 \\
 & & AdaLog~\cite{wu2024adalog} & -- & 73.32 & 79.78 & 63.47 & 72.49 & 78.19 & 80.78 & 82.21 \\
\cmidrule(l){2-11}
 & \multirow{5}{60pt}{\centering Lightweight\\reconstruction} & ERQ~\cite{zhong2024erq} & 2.6 & 71.28 & 80.02 & 61.81 & 74.17 & 79.05 & 81.16 & 83.19 \\
 & & I\&S-ViT~\cite{zhong2023isvit} & 7.7 & 74.81 & 82.33 & 65.29 & 75.75 & 80.12 & 81.14 & 82.61 \\
 & & GPTQ~\cite{frantar2023gptq} & 0.4 & 58.23 & 60.53 & 58.25 & 67.25 & 74.38 & 73.08 & 68.36 \\
 & & GPTAQ~\cite{li2025gptaq} & 0.6 & 62.53 & 49.71 & 60.64 & 70.39 & 75.33 & 77.31 & 76.15 \\
 & & ResComp~\cite{li2026rescomp} & 0.6 & 61.72 & 50.58 & 60.41 & 70.49 & 75.43 & 77.68 & 76.50 \\
\cmidrule(l){2-11}
 & & BRECQ~\cite{li2021brecq} & 52.2 & 63.42 & 72.72 & 59.28 & 58.52 & 74.84 & 77.22 & 76.30 \\
\oursrow \cellcolor{white} & \cellcolor{white} & \textbf{BRECQ}~\cite{li2021brecq} \textbf{+ Ours} & 3.3 \speedup{15.8} & 73.53 & 82.83 & 65.83 & 75.88 & 79.97 & \underline{81.81} & 83.48 \\
 & & PD-Quant~\cite{liu2023pdquant} & 281.8 & 72.95 & 82.04 & 64.71 & 72.91 & 79.08 & 80.98 & 82.30 \\
\oursrow \cellcolor{white} & \cellcolor{white} & \textbf{PD-Quant}~\cite{liu2023pdquant} \textbf{+ Ours} & 15.4 \speedup{18.3} & 75.55 & 82.99 & 66.50 & 76.46 & 79.93 & 81.43 & 83.12 \\
 & & QDrop~\cite{wei2022qdrop} & 68.7 & 72.91 & 82.24 & 64.43 & 72.11 & 79.40 & 80.99 & 82.60 \\
\oursrow \cellcolor{white} & \cellcolor{white} & \textbf{QDrop}~\cite{wei2022qdrop} \textbf{+ Ours} & 3.6 \speedup{19.1} & 72.73 & 82.83 & 65.50 & 74.09 & 78.94 & 81.04 & 82.87 \\
 & & FIMA-Q~\cite{wu2025fimaq} & 100.1 & 76.48 & 82.98 & 66.71 & \underline{76.79} & \underline{80.29} & 81.71 & 83.43 \\
\oursrow \cellcolor{white} & \cellcolor{white} & \textbf{FIMA-Q}~\cite{wu2025fimaq} \textbf{+ Ours} & 5.5 \speedup{18.2} & \underline{76.56} & 83.01 & \textbf{67.17} & 76.76 & 80.23 & \textbf{81.85} & \textbf{83.71} \\
 & & APHQ-ViT~\cite{wu2025aphqvit} & 67.3 & 76.12 & 82.26 & 66.52 & 76.51 & 80.01 & 81.43 & 83.15 \\
\oursrow \cellcolor{white} & \cellcolor{white} & \textbf{APHQ-ViT}~\cite{wu2025aphqvit} \textbf{+ Ours} & 3.6 \speedup{18.7} & 76.12 & 82.86 & \underline{67.05} & 76.67 & 80.24 & 81.36 & 83.23 \\
 & & LS-ViT~\cite{hwang2026lsvit} & 70.4 & \textbf{76.58} & \underline{83.11} & 66.88 & 76.76 & 80.27 & 81.80 & 83.51 \\
\oursrow \cellcolor{white}\multirow{-22}{*}[4pt]{4/4} & \cellcolor{white}\multirow{-12}{60pt}{\centering Rounding-based\\reconstruction} & \textbf{LS-ViT}~\cite{hwang2026lsvit} \textbf{+ Ours} & 5.2 \speedup{13.5} & 76.51 & \textbf{83.17} & 66.95 & \textbf{76.88} & \textbf{80.36} & 81.79 & \underline{83.69} \\
\bottomrule
\end{tabular}
\end{table*}

\begin{table*}[!t]
\centering
\caption{Box AP (AP$^\text{b}$, \%), mask AP (AP$^\text{m}$, \%), and average reconstruction time (min) of different PTQ methods on COCO. The best and second-best results are marked in bold and underlined, respectively.}
\label{tab:coco}
\small
\setlength{\tabcolsep}{5.6pt}
\begin{tabular}{cclccccccccc}
\toprule
\multirow{3}{*}{W/A} & \multicolumn{2}{c}{\multirow{3}{*}{Method}} & \multirow{3}{*}{\begin{tabular}[c]{@{}c@{}}Reconstruction\\Time (min)\end{tabular}} & \multicolumn{4}{c}{Mask R-CNN} & \multicolumn{4}{c}{Cascade Mask R-CNN} \\
\cmidrule(lr){5-8} \cmidrule(lr){9-12}
 & & & & \multicolumn{2}{c}{Swin-T} & \multicolumn{2}{c}{Swin-S} & \multicolumn{2}{c}{Swin-T} & \multicolumn{2}{c}{Swin-S} \\
\cmidrule(lr){5-6} \cmidrule(lr){7-8} \cmidrule(lr){9-10} \cmidrule(lr){11-12}
 & & & & AP$^\text{b}$ & AP$^\text{m}$ & AP$^\text{b}$ & AP$^\text{m}$ & AP$^\text{b}$ & AP$^\text{m}$ & AP$^\text{b}$ & AP$^\text{m}$ \\
\midrule
32/32 & \multicolumn{2}{c}{Full-Precision} & -- & 46.0 & 41.6 & 48.5 & 43.3 & 50.4 & 43.7 & 51.9 & 45.0 \\
\midrule
 & \multirow{3}{60pt}{\centering Calibration-\\only} & PTQ4ViT~\cite{yuan2022ptq4vit} & -- & 36.0 & 33.3 & 36.6 & 34.6 & 45.6 & 37.6 & 47.2 & 38.7 \\
 & & APQ-ViT~\cite{ding2022apqvit} & -- & 23.7 & 22.6 & \textbf{44.7} & 40.1 & 27.2 & 24.4 & 47.7 & 41.1 \\
 & & RepQ-ViT~\cite{li2023repqvit} & -- & 36.3 & 36.0 & 42.5 & 40.1 & 47.1 & 41.4 & 49.2 & 42.9 \\
\cmidrule(l){2-12}
 & \multirow{5}{60pt}{\centering Lightweight\\reconstruction} & ERQ~\cite{zhong2024erq} & 2.0 & \textbf{39.2} & 37.3 & 42.6 & 40.3 & 48.1 & 42.2 & 49.8 & \underline{43.7} \\
 & & I\&S-ViT~\cite{zhong2023isvit} & 5.4 & 38.2 & 37.8 & 42.4 & 40.1 & 47.8 & 42.0 & 49.6 & 43.6 \\
 & & GPTQ~\cite{frantar2023gptq} & 1.0 & 1.6 & 1.6 & 15.6 & 14.6 & 16.0 & 14.2 & 19.0 & 16.8 \\
 & & GPTAQ~\cite{li2025gptaq} & 2.0 & 3.9 & 3.6 & 26.2 & 24.1 & 10.5 & 9.3 & 31.4 & 27.5 \\
 & & ResComp~\cite{li2026rescomp} & 2.1 & 4.0 & 3.8 & 29.1 & 26.6 & 11.0 & 9.8 & 32.4 & 28.4 \\
\cmidrule(l){2-12}
 & & BRECQ~\cite{li2021brecq} & 86.4 & 32.0 & 34.0 & 33.8 & 35.3 & 44.8 & 39.3 & 45.0 & 39.3 \\
\oursrow \cellcolor{white} & \cellcolor{white} & \textbf{BRECQ}~\cite{li2021brecq} \textbf{+ Ours} & 5.2 \speedup{16.6} & 38.7 & 37.7 & 43.5 & \underline{40.8} & 48.6 & 42.4 & \textbf{50.5} & \textbf{43.9} \\
 & & QDrop~\cite{wei2022qdrop} & 97.7 & 38.5 & 37.6 & 42.4 & 40.1 & 48.2 & 42.2 & 49.0 & 42.8 \\
\oursrow \cellcolor{white} & \cellcolor{white} & \textbf{QDrop}~\cite{wei2022qdrop} \textbf{+ Ours} & 5.5 \speedup{17.8} & \underline{39.1} & \underline{37.9} & 42.3 & 39.9 & 48.6 & \underline{42.5} & 49.2 & 42.9 \\
 & & FIMA-Q~\cite{wu2025fimaq} & 110.4 & 38.9 & \underline{37.9} & 43.1 & \underline{40.8} & \underline{48.7} & \underline{42.5} & \underline{50.3} & \textbf{43.9} \\
\oursrow \cellcolor{white} & \cellcolor{white} & \textbf{FIMA-Q}~\cite{wu2025fimaq} \textbf{+ Ours} & 6.1 \speedup{18.1} & 38.9 & 37.8 & 43.4 & 40.7 & \textbf{48.8} & \underline{42.5} & 50.1 & 43.6 \\
 & & APHQ-ViT~\cite{wu2025aphqvit} & 106.1 & \textbf{39.2} & \textbf{38.1} & 43.4 & \textbf{40.9} & \textbf{48.8} & \textbf{42.6} & 50.2 & \underline{43.7} \\
\oursrow \cellcolor{white} & \cellcolor{white} & \textbf{APHQ-ViT}~\cite{wu2025aphqvit} \textbf{+ Ours} & 5.6 \speedup{18.9} & 39.0 & \underline{37.9} & \underline{43.7} & \textbf{40.9} & \underline{48.7} & \underline{42.5} & 50.1 & 43.6 \\
 & & LS-ViT~\cite{hwang2026lsvit} & 112.3 & 38.8 & 37.8 & 43.3 & \underline{40.8} & \underline{48.7} & \underline{42.5} & \textbf{50.5} & \textbf{43.9} \\
\oursrow \cellcolor{white}\multirow{-18}{*}[4pt]{4/4} & \cellcolor{white}\multirow{-10}{60pt}{\centering Rounding-based\\reconstruction} & \textbf{LS-ViT}~\cite{hwang2026lsvit} \textbf{+ Ours} & 16.4 \speedup{6.8} & 38.7 & 37.6 & 43.3 & \underline{40.8} & 48.6 & 42.4 & \underline{50.3} & \underline{43.7} \\
\bottomrule
\end{tabular}
\end{table*}

To deploy ViTs quantized with ARSL, we design a dedicated INT4 GEMM kernel based on CUTLASS~\cite{nvidia2017cutlass}, which executes each linear layer following \cref{eq:absorb}. Compared with the floating-point GEMM, the INT4 GEMM introduces extra latency from its surrounding operations, such as activation quantization and dequantization, as shown in \cref{tab:breakdown}. Although the INT4 GEMMs accelerate matrix multiplication, they only account for 23.3\% of the latency on average, while the surrounding operations take 61.9--69.6\%. In particular, the dequantization alone takes longer than the INT4 GEMMs, since it reads the 32-bit integer (INT32) GEMM outputs from global memory.

We therefore fuse these memory-bound operations into the GEMM epilogue. For the QKV, projection, and FC2 layers, the dequantization, bias addition, and the residual addition of the latter two are fused, so that the INT32 accumulators are directly dequantized in registers without being written to global memory. For the FC1 layers, the GELU activation and the requantization of the FC2 inputs are further fused. Moreover, since each per-token scale is shared by all output channels, the threads in each tile cooperatively load the scales into shared memory once and reuse them, which avoids redundant global memory accesses (K4 in \cref{tab:kernel}).

\section{Experiments}
\label{sec:experiments}

We evaluate the accuracy and reconstruction time of FastRound on three vision tasks, followed by ablation studies and the kernel efficiency.

\subsection{Experimental Setup}
\label{sec:exp_setup}

\noindent\textbf{Datasets and metrics.}
For image classification, we evaluate ViT-S/B~\cite{dosovitskiy2021vit}, DeiT-T/S/B~\cite{touvron2021deit}, and Swin-S/B~\cite{liu2021swin} on ImageNet~\cite{deng2009imagenet} and report the Top-1 accuracy on the 50,000 validation images.
For object detection and instance segmentation, we evaluate Mask R-CNN~\cite{he2017maskrcnn} and Cascade Mask R-CNN~\cite{cai2018cascade} with Swin-T/S backbones on COCO~\cite{lin2014coco} and report the box and mask Average Precision (AP) on the 5,000 val2017 images.
We use 128 and 1,024 randomly selected unlabeled training images on ImageNet, and 1 and 256 unlabeled images on COCO following APHQ-ViT~\cite{wu2025aphqvit}, for calibration and reconstruction, respectively.

\noindent\textbf{Implementation details.}
We integrate FastRound into BRECQ~\cite{li2021brecq}, PD-Quant~\cite{liu2023pdquant}, QDrop~\cite{wei2022qdrop}, LS-ViT~\cite{hwang2026lsvit}, APHQ-ViT~\cite{wu2025aphqvit}, and FIMA-Q~\cite{wu2025fimaq} (denoted as ``X + Ours''), replacing only their AdaRound-style~\cite{nagel2020adaround} rounding optimization with ARSL (1k SignSGD iterations).
The batch size and initial learning rate are 32 and $2\times10^{-3}$ on ImageNet, and 1 and $5\times10^{-3}$ on COCO, respectively.
Following the official code of FIMA-Q~\cite{wu2025fimaq}, we adopt static token-wise activation quantizers on ImageNet and layer-wise ones on COCO.
All experiments are conducted on an RTX A6000 GPU.

\noindent\textbf{Compared methods.}
We compare FastRound with three groups of methods:
calibration-only methods, \ie, PTQ4ViT~\cite{yuan2022ptq4vit}, APQ-ViT~\cite{ding2022apqvit}, RepQ-ViT~\cite{li2023repqvit}, IGQ-ViT~\cite{moon2024igqvit}, and AdaLog~\cite{wu2024adalog};
lightweight reconstruction methods, including the closed-form methods ERQ~\cite{zhong2024erq}, GPTQ~\cite{frantar2023gptq}, GPTAQ~\cite{li2025gptaq}, and ResComp~\cite{li2026rescomp}, and I\&S-ViT~\cite{zhong2023isvit};
and the above six rounding-based reconstruction methods.
The results of APQ-ViT and IGQ-ViT are taken from their original papers since their codes are unavailable, and the other methods are re-run with their official codes and default hyper-parameters.

\subsection{Comparison on ImageNet}
\label{sec:exp_imagenet}

\Cref{tab:imagenet} compares FastRound with the three groups of methods on ImageNet under the W3A3 and W4A4 settings.
\textbf{\textit{First}}, rounding-based methods take 52.0--282.0 mins of reconstruction, much longer than the lightweight methods (0.4--7.7 mins), while the recent LS-ViT, APHQ-ViT, and FIMA-Q achieve state-of-the-art accuracy, outperforming the best lightweight method I\&S-ViT by 10.10--10.77\% at W3A3 on average.
Since they learn the quantized value of each weight through gradient-based optimization, the reconstruction error is reduced.
\textbf{\textit{Second}}, with FastRound, the reconstruction time of these frameworks is reduced from 52.0--282.0 mins to 3.3--15.5 mins, \ie, 13.5--21.3$\times$ faster, approaching the lightweight methods, while ``X + Ours'' maintains comparable accuracy.
The speedup arises since FastRound adopts the short-iteration SignRound, while the accuracy is maintained since ARSL provides element-wise grids.

\subsection{Comparison on COCO}
\label{sec:exp_coco}

\Cref{tab:coco} compares FastRound with the three groups of methods on COCO under the W4A4 setting.
PD-Quant~\cite{liu2023pdquant} is excluded, since its prediction difference loss is defined on the classification outputs.
FastRound maintains the accuracy of the rounding-based frameworks, changing the box AP by $-0.2$ to $+0.6$ and the mask AP by $-0.3$ to $+0.3$ for QDrop, LS-ViT, APHQ-ViT, and FIMA-Q and even improving BRECQ by 3.8--9.7 box AP, while reducing their reconstruction time from 86.4--112.3 mins to 5.2--16.4 mins, \ie, 6.8--18.9$\times$ faster.
LS-ViT has a smaller speedup (6.8$\times$), since its least-squares Hessian is computed in each block regardless of the number of iterations.

\begin{figure}[t]
  \centering
  \includegraphics[width=\linewidth]{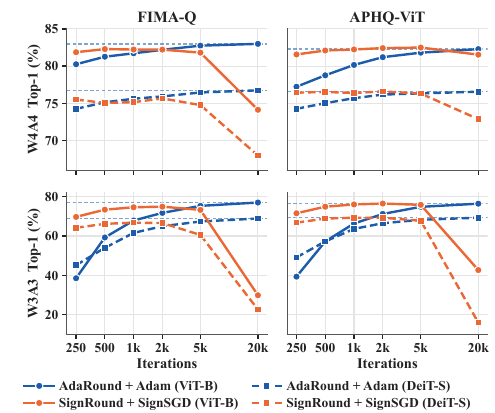}
  \caption{Top-1 accuracy on ImageNet with different numbers of iterations. Dashed horizontal lines denote AdaRound + Adam at 20k iterations.}
  \label{fig:iter_abl}
\end{figure}

\subsection{Ablation Study}
\label{sec:ablation}

We ablate the number of iterations and the two components of ARSL, \ie, the rank-1 scales and AAT.
Unless otherwise specified, the ablation studies are conducted on ImageNet with QDrop, LS-ViT, APHQ-ViT, and FIMA-Q under W3A3 and W4A4, and report the Top-1 accuracy averaged over the seven models.

\begin{table}[t]
\centering
\caption{Top-1 accuracy (\%) of rank-1 scales without absorption on ImageNet.}
\label{tab:abl_rank1}
\footnotesize
\setlength{\tabcolsep}{1.7pt}
\begin{tabular*}{\linewidth}{@{\extracolsep{\fill}}clccccc@{}}
\toprule
W/A & Configuration & LS-ViT & APHQ-ViT & FIMA-Q & QDrop & Avg. \\
\midrule
 & $\boldsymbol{d}$ & 70.52 & 70.84 & 70.20 & 61.96 & 68.38 \\
 & $\boldsymbol{r}$ & 71.08 & 71.40 & 70.79 & 57.34 & 67.65 \\
 & Element-wise scale & \textbf{72.80} & \textbf{73.21} & \textbf{72.61} & \textbf{64.90} & \textbf{70.88} \\
\multirow{-4}{*}{3/3} & $\boldsymbol{d}\&\boldsymbol{r}$ (Ours) & \underline{71.35} & \underline{71.71} & \underline{71.04} & \underline{62.72} & \underline{69.21} \\
\midrule
 & $\boldsymbol{d}$ & 78.31 & 78.04 & 78.28 & \underline{75.96} & \underline{77.65} \\
 & $\boldsymbol{r}$ & 78.40 & 78.17 & 78.39 & 75.51 & 77.62 \\
 & Element-wise scale & \textbf{78.83} & \textbf{78.57} & \textbf{78.78} & \textbf{76.10} & \textbf{78.07} \\
\multirow{-4}{*}{4/4} & $\boldsymbol{d}\&\boldsymbol{r}$ (Ours) & \underline{78.49} & \underline{78.35} & \underline{78.44} & 75.25 & 77.63 \\
\bottomrule
\end{tabular*}
\end{table}

\noindent\textbf{Effect of the number of iterations.}
To verify that the sign-based optimization converges within a short budget, we replace AdaRound + Adam with SignRound + SignSGD in APHQ-ViT and FIMA-Q without ARSL, and vary the number of iterations from 250 to 20k on DeiT-S and ViT-B, as shown in \cref{fig:iter_abl}.
\textbf{\textit{First}}, SignRound + SignSGD converges at 1k iterations to an accuracy within 2.43\% of AdaRound + Adam with 20k iterations, \ie, with only 1/20 of the iterations.
Since each rounding decision only depends on the side of the threshold (Eq.~\eqref{eq:weight_quant}), SignSGD updates all rounding variables with the same step size along their gradient signs, so that they can cross the threshold within a few iterations~\cite{cheng2024signround}.
\textbf{\textit{Second}}, the accuracy of SignRound + SignSGD starts to decline at around 5k iterations and collapses to 15.85--42.64\% at W3A3 with 20k iterations.
This collapse may arise since the sign-based updates do not shrink as the gradients vanish near convergence. With 20k iterations, their total length far exceeds the bounded range $[-0.5, 0.5]$ of the rounding variables, so that the updates keep pushing them across the rounding thresholds after convergence.
Therefore, FastRound adopts 1k iterations to achieve fast and stable reconstruction.

\noindent\textbf{Effect of rank-1 scales.}
To analyze the rank-1 scales, we learn only $\boldsymbol{d}$, only $\boldsymbol{r}$, both ($\boldsymbol{d}\&\boldsymbol{r}$), and element-wise scales as an upper bound, all without absorption and with 1k iterations, as shown in \cref{tab:abl_rank1}.
\textbf{\textit{First}}, the element-wise scales improve over learning only $\boldsymbol{d}$ by 2.50\% and 0.42\% on average at W3A3 and W4A4, respectively, indicating that with few iterations, the rounding variables can hardly move the weights onto suitable integer values within the shared channel-wise grid.
\textbf{\textit{Second}}, $\boldsymbol{d}\&\boldsymbol{r}$ outperforms both $\boldsymbol{d}$ and $\boldsymbol{r}$ in most settings, especially at W3A3, by 0.83\% and 1.56\% on average.
This gain arises since $\boldsymbol{d}$ or $\boldsymbol{r}$ alone shares the scale along the input or output channels, respectively, whereas $\boldsymbol{d}\&\boldsymbol{r}$ assigns each weight its own scale $r_kd_n$, providing a finer quantization grid for the few-iteration rounding.
\textbf{\textit{Third}}, $\boldsymbol{d}\&\boldsymbol{r}$ still falls behind the element-wise scales by 1.67\% and 0.44\% on average at W3A3 and W4A4, respectively, since the rank-1 scales are constrained to the outer product of two vectors and thus do not fit arbitrary scale matrices.
However, the element-wise scales require $KN$ parameters per layer and are incompatible with INT-GEMM, whereas our rank-1 scales only require ($K+N$) parameters and support INT-GEMM through absorption.

\begin{table}[t]
\centering
\caption{Top-1 accuracy (\%) of absorption-aware training on ImageNet, where $\boldsymbol{d}\&\boldsymbol{r}$ is learned in all configurations.}
\label{tab:abl_aat}
\footnotesize
\setlength{\tabcolsep}{1.7pt}
\resizebox{\linewidth}{!}{%
\begin{tabular}{@{}clcccccc@{}}
\toprule
W/A & Configuration & INT-GEMM & LS-ViT & APHQ-ViT & FIMA-Q & QDrop & Avg. \\
\midrule
 & w/o AAT & \xmark & \textbf{71.35} & \textbf{71.71} & \textbf{71.04} & \underline{62.72} & \underline{69.21} \\
 & Post-hoc & \cmark & 68.50 & 69.13 & 67.90 & 59.95 & 66.37 \\
\oursrow \cellcolor{white}\multirow{-3}{*}{3/3} & AAT (Ours) & \cmark & \underline{71.06} & \underline{71.32} & \underline{70.75} & \textbf{66.07} & \textbf{69.80} \\
\midrule
 & w/o AAT & \xmark & \textbf{78.49} & \textbf{78.35} & \underline{78.44} & \underline{75.25} & \underline{77.63} \\
 & Post-hoc & \cmark & 77.49 & 77.71 & 77.48 & 73.21 & 76.47 \\
\oursrow \cellcolor{white}\multirow{-3}{*}{4/4} & AAT (Ours) & \cmark & \underline{78.48} & \underline{78.22} & \textbf{78.47} & \textbf{76.86} & \textbf{78.01} \\
\bottomrule
\end{tabular}%
}
\end{table}

\noindent\textbf{Effect of AAT.}
To analyze AAT, we learn $\boldsymbol{d}\&\boldsymbol{r}$ without absorption (w/o AAT), further absorb $\boldsymbol{r}$ after reconstruction (post-hoc), and learn $\boldsymbol{d}\&\boldsymbol{r}$ with AAT, as shown in \cref{tab:abl_aat}.
\textbf{\textit{First}}, post-hoc absorption degrades $\boldsymbol{d}\&\boldsymbol{r}$ w/o AAT by 2.84\% and 1.16\% on average at W3A3 and W4A4, respectively, since the post-hoc absorbed $\boldsymbol{r}$ loses information through activation quantization and perturbs the integer codes of the activations, to which the weights learned without absorption are not adapted.
\textbf{\textit{Second}}, AAT learns $\boldsymbol{r}$, $\boldsymbol{d}$, and the rounding variables under the quantization of the absorbed activations, improving over post-hoc absorption by 3.43\% and 1.54\% on average.
\textbf{\textit{Third}}, compared with w/o AAT, AAT achieves comparable or even higher accuracy, possibly since the absorbed $\boldsymbol{r}$ also smooths the activation channels before quantization, similar to SmoothQuant~\cite{xiao2023smoothquant}.

\subsection{Inference Efficiency}
\label{sec:exp_kernel}

To evaluate the practical acceleration, we deploy the W4A4 models with the kernel in \cref{sec:kernel} and compare them with the FP32 and FP16 models.
We report the latency per image, \ie, the forward latency with a batch size of 64 divided by the batch size~\cite{wu2025aphqvit}, which is measured with CUDA Graphs on an RTX A6000 GPU and taken as the fastest of 100 replays over three runs.

\noindent\textbf{Kernel optimizations.}
We first evaluate the average latency of the seven ViTs on ImageNet and progressively add the optimizations in \cref{sec:kernel}, \ie, the plain INT4 GEMM with absorbed $\boldsymbol{r}$ (K1), dequantization fusion (K2), nonlinear fusion (K3), and scale broadcasting (K4), as shown in \cref{tab:kernel}.
\textbf{\textit{First}}, with the complete kernel, the W4A4 models achieve an average speedup of 7.64$\times$ over FP32 and are faster than FP16.
This speedup arises since ARSL keeps the summation purely integer for the INT4 Tensor Cores.
\textbf{\textit{Second}}, K1 is even slower than FP16 (0.57 \vs 0.42 ms), while progressively adding K2, K3, and K4 reduces the latency from 0.57 to 0.21 ms, \ie, 2.00$\times$ faster than FP16.
These gains arise since the fusion removes the memory-bound kernels and the broadcasting removes the redundant global memory accesses of the per-token scales.

\begin{table}[t]
\centering
\caption{Inference latency per image (ms) and speedup over FP32 with different kernel optimizations, both averaged over seven ViTs.}
\label{tab:kernel}
\footnotesize
\setlength{\tabcolsep}{5pt}
\begin{tabular}{lcccccc}
\toprule
Precision & K1 & K2 & K3 & K4 & Latency (ms) & Speedup \\
\midrule
FP32 & & & & & 1.59 & 1.00$\times$ \\
FP16 & & & & & 0.42 & 4.00$\times$ \\
\cmidrule(lr){1-7}
 & \cmark & & & & 0.57 & 2.67$\times$ \\
 & \cmark & \cmark & & & 0.46 & 3.33$\times$ \\
 & \cmark & \cmark & \cmark & & 0.34 & 4.51$\times$ \\
\oursrow \cellcolor{white}\multirow{-4}{*}{W4A4} & \cmark & \cmark & \cmark & \cmark & \textbf{0.21} & \textbf{7.64$\times$} \\
\bottomrule
\end{tabular}
\end{table}

\begin{table}[t]
\centering
\caption{Inference latency per image (ms) and speedups of large vision encoders.}
\label{tab:large_vit}
\footnotesize
\setlength{\tabcolsep}{2.4pt}
\begin{tabular}{lcccccc}
\toprule
\multirow{2}{*}{Model} & \multirow{2}{*}{Params} & \multicolumn{3}{c}{Latency (ms)} & \multicolumn{2}{c}{Speedup} \\
\cmidrule(lr){3-5} \cmidrule(lr){6-7}
 & & FP32 & FP16 & W4A4 & vs FP32 & vs FP16 \\
\midrule
InternViT-300M & 0.3B & 48.31 & 8.39 & 3.78 & 12.78$\times$ & 2.22$\times$ \\
SigLIP-So400m & 0.4B & 63.39 & 12.80 & 5.33 & 11.89$\times$ & 2.40$\times$ \\
DINOv3 ViT-H+ & 0.8B & 95.97 & 16.47 & 6.52 & 14.72$\times$ & 2.53$\times$ \\
InternViT-6B & 5.5B & 710.15 & 118.26 & 40.17 & 17.68$\times$ & 2.94$\times$ \\
\bottomrule
\end{tabular}
\end{table}

\noindent\textbf{Generalization to large vision encoders.}
We further deploy the kernel on the vision encoders of recent multimodal LLMs and vision foundation models, \ie, InternViT-300M/6B~\cite{chen2024internvl}, SigLIP-So400m~\cite{zhai2023siglip,alabdulmohsin2023shape}, and DINOv3 ViT-H+~\cite{simeoni2025dinov3}, with 448$\times$448 inputs, where the model-specific operators are fused into both our kernel and the FP16 baselines, which are 20--36\% faster than the official implementations.
As shown in \cref{tab:large_vit}, our W4A4 kernel achieves 2.22--2.94$\times$ speedups over FP16 and 11.89--17.68$\times$ over FP32, and the speedup increases with the model size.
This verifies that our kernel generalizes to vision encoders with different architectures and model scales.

\section{Conclusion}
\label{sec:conclusion}

In this paper, we present FastRound, a fast rounding reconstruction method for low-bit ViT PTQ.
We show that short-iteration sign-based optimization suffices to determine the rounding decisions, while the element-wise quantization grids provided by ARSL compensate for the reduced iterations, and AAT preserves this flexibility under INT-GEMM execution.
Integrated into six reconstruction frameworks, FastRound reduces the reconstruction time by an order of magnitude while maintaining comparable accuracy, and its dedicated kernel turns the low-bit computation into practical speedups.

{
    \small
    \section*{LLM Usage Statement}
We used Claude (Anthropic) and ChatGPT (OpenAI) only to edit or refine
author-produced content: polishing the text and the descriptions of related
work, debugging and refactoring code, refining experiment scripts and checking
the consistency of reported results, adjusting figure scripts and layout. No LLMs were used for data creation or annotation. All ideas,
experiments, results, and citations were produced and verified by the authors,
who take full responsibility for the content of this paper.
}

{
    \small
    \bibliographystyle{ieeenat_fullname}
    \bibliography{main}
}

\clearpage

\renewcommand{\thesection}{\Alph{section}}
\renewcommand{\theHsection}{supp.\Alph{section}}
\setcounter{section}{0}
\renewcommand{\thetable}{S\arabic{table}}
\renewcommand{\theHtable}{supp.\arabic{table}}
\setcounter{table}{0}

\twocolumn[{%
  \centering
  \Large
  \textbf{\thetitle}\\
  \vspace{0.5em}Supplementary Material \\
  \vspace{1.0em}
  \par\normalsize
  \captionsetup{position=top,hypcap=false}   %
  \captionof{table}{Per-model Top-1 accuracy (\%) of rank-1 scales without absorption on ImageNet. The averages are reported in \cref*{tab:abl_rank1}.}
  \label{tab:supp_rank1}
  \small
  \setlength{\tabcolsep}{6pt}
  \begin{tabular}{cllcccccccc}
  \toprule
  W/A & Method & Configuration & ViT-S & ViT-B & DeiT-T & DeiT-S & DeiT-B & Swin-S & Swin-B & Avg. \\
  \midrule
   &  & $\boldsymbol{d}$ & 61.15 & 76.74 & 53.74 & 69.01 & 76.50 & 77.20 & 79.30 & 70.52 \\
   &  & $\boldsymbol{r}$ & 62.67 & 76.77 & 54.98 & 69.58 & 76.76 & 77.35 & 79.42 & 71.08 \\
   &  & Element-wise scale & 66.36 & 78.42 & 57.66 & 70.99 & 77.22 & 78.45 & 80.48 & 72.80 \\
   & \multirow{-4}{*}{LS-ViT} & $\boldsymbol{d}\&\boldsymbol{r}$ & 62.71 & 77.61 & 54.63 & 70.01 & 76.88 & 77.80 & 79.81 & 71.35 \\
  \cmidrule(l){2-11}
   &  & $\boldsymbol{d}$ & 62.49 & 76.07 & 55.14 & 69.29 & 76.93 & 76.81 & 79.16 & 70.84 \\
   &  & $\boldsymbol{r}$ & 64.29 & 76.13 & 56.40 & 69.94 & 77.17 & 77.03 & 78.83 & 71.40 \\
   &  & Element-wise scale & 67.35 & 77.80 & 59.34 & 71.49 & 77.89 & 78.27 & 80.36 & 73.21 \\
   & \multirow{-4}{*}{APHQ-ViT} & $\boldsymbol{d}\&\boldsymbol{r}$ & 64.21 & 77.20 & 56.66 & 70.52 & 77.32 & 77.05 & 79.04 & 71.71 \\
  \cmidrule(l){2-11}
   &  & $\boldsymbol{d}$ & 60.22 & 76.34 & 53.78 & 68.76 & 76.52 & 76.74 & 79.02 & 70.20 \\
   &  & $\boldsymbol{r}$ & 62.28 & 76.20 & 54.79 & 69.36 & 76.66 & 77.07 & 79.18 & 70.79 \\
   &  & Element-wise scale & 65.57 & 78.06 & 57.73 & 70.74 & 77.25 & 78.62 & 80.32 & 72.61 \\
   & \multirow{-4}{*}{FIMA-Q} & $\boldsymbol{d}\&\boldsymbol{r}$ & 61.97 & 76.96 & 54.90 & 69.71 & 76.89 & 77.56 & 79.32 & 71.04 \\
  \cmidrule(l){2-11}
   &  & $\boldsymbol{d}$ & 43.34 & 67.33 & 49.09 & 60.00 & 65.79 & 73.30 & 74.88 & 61.96 \\
   &  & $\boldsymbol{r}$ & 38.94 & 43.25 & 49.32 & 58.33 & 63.57 & 72.76 & 75.24 & 57.34 \\
   &  & Element-wise scale & 45.66 & 74.37 & 52.82 & 61.49 & 66.89 & 75.34 & 77.71 & 64.90 \\
  \multirow{-16}{*}{3/3} & \multirow{-4}{*}{QDrop} & $\boldsymbol{d}\&\boldsymbol{r}$ & 43.45 & 73.00 & 49.75 & 59.22 & 66.26 & 72.73 & 74.62 & 62.72 \\
  \midrule
   &  & $\boldsymbol{d}$ & 76.29 & 82.93 & 66.90 & 76.50 & 80.25 & 81.69 & 83.61 & 78.31 \\
   &  & $\boldsymbol{r}$ & 76.38 & 83.03 & 67.04 & 76.70 & 80.30 & 81.79 & 83.56 & 78.40 \\
   &  & Element-wise scale & 77.32 & 83.21 & 67.75 & 77.15 & 80.46 & 82.03 & 83.87 & 78.83 \\
   & \multirow{-4}{*}{LS-ViT} & $\boldsymbol{d}\&\boldsymbol{r}$ & 76.37 & 83.27 & 67.04 & 76.73 & 80.47 & 81.74 & 83.78 & 78.49 \\
  \cmidrule(l){2-11}
   &  & $\boldsymbol{d}$ & 75.91 & 82.23 & 66.89 & 76.38 & 80.14 & 81.43 & 83.31 & 78.04 \\
   &  & $\boldsymbol{r}$ & 76.31 & 82.61 & 66.75 & 76.72 & 80.21 & 81.31 & 83.25 & 78.17 \\
   &  & Element-wise scale & 77.05 & 82.79 & 67.62 & 77.21 & 80.22 & 81.66 & 83.41 & 78.57 \\
   & \multirow{-4}{*}{APHQ-ViT} & $\boldsymbol{d}\&\boldsymbol{r}$ & 76.25 & 82.87 & 67.08 & 76.92 & 80.47 & 81.45 & 83.37 & 78.35 \\
  \cmidrule(l){2-11}
   &  & $\boldsymbol{d}$ & 75.99 & 82.92 & 66.64 & 76.64 & 80.31 & 81.67 & 83.76 & 78.28 \\
   &  & $\boldsymbol{r}$ & 76.31 & 82.98 & 66.86 & 76.79 & 80.40 & 81.75 & 83.63 & 78.39 \\
   &  & Element-wise scale & 76.99 & 83.18 & 67.90 & 77.19 & 80.36 & 82.00 & 83.87 & 78.78 \\
   & \multirow{-4}{*}{FIMA-Q} & $\boldsymbol{d}\&\boldsymbol{r}$ & 76.28 & 83.11 & 67.09 & 76.85 & 80.33 & 81.79 & 83.65 & 78.44 \\
  \cmidrule(l){2-11}
   &  & $\boldsymbol{d}$ & 69.81 & 82.18 & 64.59 & 73.64 & 78.11 & 80.72 & 82.67 & 75.96 \\
   &  & $\boldsymbol{r}$ & 68.33 & 82.15 & 64.70 & 73.76 & 76.20 & 80.77 & 82.66 & 75.51 \\
   &  & Element-wise scale & 68.99 & 82.39 & 65.43 & 73.69 & 78.14 & 81.11 & 82.95 & 76.10 \\
  \multirow{-16}{*}{4/4} & \multirow{-4}{*}{QDrop} & $\boldsymbol{d}\&\boldsymbol{r}$ & 69.07 & 82.17 & 64.50 & 71.99 & 76.30 & 80.51 & 82.24 & 75.25 \\
  \bottomrule
  \end{tabular}
  \par\vspace{\dbltextfloatsep}
}]

This supplementary material provides the per-model results of the ablation studies (\cref{sec:supp_abl}) and the kernel experiments (\cref{sec:supp_kernel}), and the accuracy of our INT4 kernel compared with the fake-quantized models (\cref{sec:supp_kernel_acc}).

\section{Per-Model Results of Ablation Studies}
\label{sec:supp_abl}

\cref{tab:supp_rank1,tab:supp_aat} report the per-model Top-1 accuracy of the ablation studies on the rank-1 scales and AAT in \cref*{sec:ablation}, whose averages over the seven models are reported in \cref*{tab:abl_rank1,tab:abl_aat}, respectively.
Each setting is run once with the seed 3407.

\begin{table*}[t]
\centering
\caption{Per-model Top-1 accuracy (\%) of absorption-aware training on ImageNet, where $\boldsymbol{d}\&\boldsymbol{r}$ is learned in all configurations. Only post-hoc absorption and AAT support INT-GEMM. The averages are reported in \cref*{tab:abl_aat}.}
\label{tab:supp_aat}
\small
\setlength{\tabcolsep}{6pt}
\begin{tabular}{cllcccccccc}
\toprule
W/A & Method & Configuration & ViT-S & ViT-B & DeiT-T & DeiT-S & DeiT-B & Swin-S & Swin-B & Avg. \\
\midrule
 &  & w/o AAT & 62.71 & 77.61 & 54.63 & 70.01 & 76.88 & 77.80 & 79.81 & 71.35 \\
 &  & Post-hoc & 57.49 & 74.62 & 52.22 & 67.49 & 74.96 & 75.57 & 77.14 & 68.50 \\
\oursrow \cellcolor{white} & \cellcolor{white}\multirow{-3}{*}{LS-ViT} & AAT (Ours) & 62.84 & 77.25 & 54.27 & 69.59 & 77.05 & 77.26 & 79.19 & 71.06 \\
\cmidrule(l){2-11}
 &  & w/o AAT & 64.21 & 77.20 & 56.66 & 70.52 & 77.32 & 77.05 & 79.04 & 71.71 \\
 &  & Post-hoc & 59.92 & 75.37 & 53.91 & 68.12 & 76.47 & 73.65 & 76.43 & 69.13 \\
\oursrow \cellcolor{white} & \cellcolor{white}\multirow{-3}{*}{APHQ-ViT} & AAT (Ours) & 63.50 & 76.79 & 56.30 & 70.24 & 77.15 & 76.51 & 78.76 & 71.32 \\
\cmidrule(l){2-11}
 &  & w/o AAT & 61.97 & 76.96 & 54.90 & 69.71 & 76.89 & 77.56 & 79.32 & 71.04 \\
 &  & Post-hoc & 56.02 & 74.08 & 51.46 & 67.36 & 75.41 & 74.52 & 76.41 & 67.90 \\
\oursrow \cellcolor{white} & \cellcolor{white}\multirow{-3}{*}{FIMA-Q} & AAT (Ours) & 62.15 & 76.95 & 54.19 & 69.14 & 76.91 & 77.31 & 78.58 & 70.75 \\
\cmidrule(l){2-11}
 &  & w/o AAT & 43.45 & 73.00 & 49.75 & 59.22 & 66.26 & 72.73 & 74.62 & 62.72 \\
 &  & Post-hoc & 39.10 & 71.85 & 48.69 & 60.31 & 61.26 & 66.09 & 72.36 & 59.95 \\
\oursrow \cellcolor{white}\multirow{-12}{*}{3/3} & \cellcolor{white}\multirow{-3}{*}{QDrop} & AAT (Ours) & 52.51 & 76.65 & 51.70 & 60.89 & 69.66 & 74.80 & 76.29 & 66.07 \\
\midrule
 &  & w/o AAT & 76.37 & 83.27 & 67.04 & 76.73 & 80.47 & 81.74 & 83.78 & 78.49 \\
 &  & Post-hoc & 74.34 & 82.22 & 65.66 & 75.67 & 80.03 & 81.28 & 83.21 & 77.49 \\
\oursrow \cellcolor{white} & \cellcolor{white}\multirow{-3}{*}{LS-ViT} & AAT (Ours) & 76.51 & 83.17 & 66.95 & 76.88 & 80.36 & 81.79 & 83.69 & 78.48 \\
\cmidrule(l){2-11}
 &  & w/o AAT & 76.25 & 82.87 & 67.08 & 76.92 & 80.47 & 81.45 & 83.37 & 78.35 \\
 &  & Post-hoc & 75.36 & 82.36 & 66.55 & 76.23 & 80.29 & 80.55 & 82.65 & 77.71 \\
\oursrow \cellcolor{white} & \cellcolor{white}\multirow{-3}{*}{APHQ-ViT} & AAT (Ours) & 76.12 & 82.86 & 67.05 & 76.67 & 80.24 & 81.36 & 83.23 & 78.22 \\
\cmidrule(l){2-11}
 &  & w/o AAT & 76.28 & 83.11 & 67.09 & 76.85 & 80.33 & 81.79 & 83.65 & 78.44 \\
 &  & Post-hoc & 74.14 & 82.34 & 66.01 & 75.78 & 79.74 & 81.29 & 83.03 & 77.48 \\
\oursrow \cellcolor{white} & \cellcolor{white}\multirow{-3}{*}{FIMA-Q} & AAT (Ours) & 76.56 & 83.01 & 67.17 & 76.76 & 80.23 & 81.85 & 83.71 & 78.47 \\
\cmidrule(l){2-11}
 &  & w/o AAT & 69.07 & 82.17 & 64.50 & 71.99 & 76.30 & 80.51 & 82.24 & 75.25 \\
 &  & Post-hoc & 64.24 & 81.52 & 61.39 & 69.09 & 75.74 & 78.51 & 81.96 & 73.21 \\
\oursrow \cellcolor{white}\multirow{-12}{*}{4/4} & \cellcolor{white}\multirow{-3}{*}{QDrop} & AAT (Ours) & 72.73 & 82.83 & 65.50 & 74.09 & 78.94 & 81.04 & 82.87 & 76.86 \\
\bottomrule
\end{tabular}
\end{table*}

\subsection{Rank-1 Scales}
\label{sec:supp_rank1}

As shown in \cref{tab:supp_rank1}, the trends of the averages hold for most models.
$\boldsymbol{d}\&\boldsymbol{r}$ outperforms $\boldsymbol{d}$ in 40 of the 42 settings of LS-ViT, APHQ-ViT, and FIMA-Q, and the element-wise scales outperform $\boldsymbol{d}\&\boldsymbol{r}$ in 51 of all the 56 settings.
QDrop fluctuates more across models and configurations.
In particular, for QDrop on ViT-B at W3A3, the reconstruction of the 11th block diverged in the first run with the element-wise scales (35.21\%), and we report a rerun with the same command (74.37\%, while another rerun gives 74.26\%).
With only $\boldsymbol{r}$, all three runs diverged at the same block (43.25\%, 57.17\%, and 38.45\%), and we report the first one.
\begin{table*}[t]
\centering
\caption{Per-model inference latency per image (ms) and speedup over FP32 with different kernel optimizations on an RTX A6000 GPU, with a batch size of 64. The averages (Avg.) are reported in \cref*{tab:kernel}.}
\label{tab:supp_kernel}
\small
\setlength{\tabcolsep}{4.2pt}
\begin{tabular}{cccccccccccccc}
\toprule
 & Precision & K1 & K2 & K3 & K4 & ViT-S & ViT-B & DeiT-T & DeiT-S & DeiT-B & Swin-S & Swin-B & Avg. \\
\midrule
 & FP32 &  &  &  &  & 0.684 & 2.299 & 0.283 & 0.683 & 2.304 & 1.974 & 2.935 & 1.595 \\
 & FP16 &  &  &  &  & 0.168 & 0.471 & 0.076 & 0.167 & 0.468 & 0.641 & 0.923 & 0.416 \\
\cmidrule(l){2-14}
 & W4A4 & \cmark &  &  &  & 0.300 & 0.642 & 0.145 & 0.300 & 0.642 & 0.843 & 1.109 & 0.569 \\
 & W4A4 & \cmark & \cmark &  &  & 0.231 & 0.512 & 0.120 & 0.231 & 0.512 & 0.698 & 0.910 & 0.459 \\
 & W4A4 & \cmark & \cmark & \cmark &  & 0.173 & 0.362 & 0.091 & 0.173 & 0.362 & 0.549 & 0.698 & 0.344 \\
\oursrow \cellcolor{white}\multirow{-6}{*}{\begin{tabular}[c]{@{}c@{}}Latency\\(ms)\end{tabular}} & W4A4 & \cmark & \cmark & \cmark & \cmark & \textbf{0.099} & \textbf{0.211} & \textbf{0.053} & \textbf{0.099} & \textbf{0.211} & \textbf{0.343} & \textbf{0.432} & \textbf{0.207} \\
\midrule
 & FP32 &  &  &  &  & 1.00$\times$ & 1.00$\times$ & 1.00$\times$ & 1.00$\times$ & 1.00$\times$ & 1.00$\times$ & 1.00$\times$ & 1.00$\times$ \\
 & FP16 &  &  &  &  & 4.08$\times$ & 4.88$\times$ & 3.74$\times$ & 4.09$\times$ & 4.93$\times$ & 3.08$\times$ & 3.18$\times$ & 4.00$\times$ \\
\cmidrule(l){2-14}
 & W4A4 & \cmark &  &  &  & 2.28$\times$ & 3.58$\times$ & 1.95$\times$ & 2.28$\times$ & 3.59$\times$ & 2.34$\times$ & 2.65$\times$ & 2.67$\times$ \\
 & W4A4 & \cmark & \cmark &  &  & 2.96$\times$ & 4.49$\times$ & 2.37$\times$ & 2.96$\times$ & 4.50$\times$ & 2.83$\times$ & 3.22$\times$ & 3.33$\times$ \\
 & W4A4 & \cmark & \cmark & \cmark &  & 3.96$\times$ & 6.35$\times$ & 3.11$\times$ & 3.96$\times$ & 6.37$\times$ & 3.59$\times$ & 4.20$\times$ & 4.51$\times$ \\
\oursrow \cellcolor{white}\multirow{-6}{*}{\begin{tabular}[c]{@{}c@{}}Speedup\\over FP32\end{tabular}} & W4A4 & \cmark & \cmark & \cmark & \cmark & \textbf{6.88$\times$} & \textbf{10.88$\times$} & \textbf{5.36$\times$} & \textbf{6.91$\times$} & \textbf{10.90$\times$} & \textbf{5.75$\times$} & \textbf{6.79$\times$} & \textbf{7.64$\times$} \\
\bottomrule
\end{tabular}
\end{table*}

\begin{table*}[t]
\centering
\caption{Top-1 accuracy (\%) of the W4A4 ``X + Ours'' models on ImageNet with fake quantization and with our INT4 kernel. $\Delta$ denotes the accuracy of the kernel minus that of fake quantization. The fake-quantized results are those in \cref*{tab:imagenet}.}
\label{tab:supp_kernel_acc}
\small
\setlength{\tabcolsep}{6pt}
\begin{tabular}{llcccccccc}
\toprule
Method & Implementation & ViT-S & ViT-B & DeiT-T & DeiT-S & DeiT-B & Swin-S & Swin-B & Avg. \\
\midrule
 & Fake-quant & 76.51 & 83.17 & 66.95 & 76.88 & 80.36 & 81.79 & 83.69 & 78.48 \\
 & INT4 kernel & 76.56 & 83.12 & 66.92 & 76.78 & 80.40 & 81.83 & 83.64 & 78.46 \\
\multirow{-3}{*}{LS-ViT} & $\Delta$ & +0.05 & $-$0.05 & $-$0.03 & $-$0.10 & +0.04 & +0.04 & $-$0.05 & $-$0.02 \\
\midrule
 & Fake-quant & 76.12 & 82.86 & 67.05 & 76.67 & 80.24 & 81.36 & 83.23 & 78.22 \\
 & INT4 kernel & 76.14 & 82.80 & 67.11 & 76.76 & 80.29 & 81.29 & 83.08 & 78.21 \\
\multirow{-3}{*}{APHQ-ViT} & $\Delta$ & +0.02 & $-$0.06 & +0.06 & +0.09 & +0.05 & $-$0.07 & $-$0.15 & $-$0.01 \\
\midrule
 & Fake-quant & 76.56 & 83.01 & 67.17 & 76.76 & 80.23 & 81.85 & 83.71 & 78.47 \\
 & INT4 kernel & 76.52 & 83.22 & 67.04 & 76.66 & 80.35 & 81.77 & 83.60 & 78.45 \\
\multirow{-3}{*}{FIMA-Q} & $\Delta$ & $-$0.04 & +0.21 & $-$0.13 & $-$0.10 & +0.12 & $-$0.08 & $-$0.11 & $-$0.02 \\
\midrule
 & Fake-quant & 72.73 & 82.83 & 65.50 & 74.09 & 78.94 & 81.04 & 82.87 & 76.86 \\
 & INT4 kernel & 72.68 & 82.82 & 65.52 & 74.29 & 79.06 & 81.19 & 82.91 & 76.92 \\
\multirow{-3}{*}{QDrop} & $\Delta$ & $-$0.05 & $-$0.01 & +0.02 & +0.20 & +0.12 & +0.15 & +0.04 & +0.06 \\
\bottomrule
\end{tabular}
\end{table*}

\subsection{Absorption-Aware Training}
\label{sec:supp_aat}

As shown in \cref{tab:supp_aat}, post-hoc absorption degrades $\boldsymbol{d}\&\boldsymbol{r}$ w/o AAT in 55 of the 56 settings, while AAT outperforms post-hoc absorption in 55 of the 56 settings, \eg, by 0.68--6.13\% at W3A3 for LS-ViT, APHQ-ViT, and FIMA-Q.

\section{Kernel Results}
\label{sec:supp_kernel}

\subsection{Per-Model Latency}
\label{sec:supp_kernel_lat}

\cref{tab:supp_kernel} reports the per-image latency and the speedup over FP32 of each ViT with different kernel optimizations, whose averages over the seven ViTs are reported in \cref*{tab:kernel}.
\textbf{\textit{First}}, the plain INT4 GEMM with absorbed $\boldsymbol{r}$ (K1) is slower than FP16 on all the seven ViTs, with 1.20--1.92$\times$ the latency of FP16.
\textbf{\textit{Second}}, each of K2, K3, and K4 reduces the latency of every model, and the complete kernel is 1.43--2.23$\times$ faster than FP16 and 5.36--10.90$\times$ faster than FP32.
\textbf{\textit{Third}}, the speedups over FP32 are the largest on ViT-B and DeiT-B (10.88$\times$ and 10.90$\times$), since the FP32 GEMMs account for 78.2\% and 77.7\% of their latency, compared with 54.1--65.3\% on the other models, as measured with a batch size of 128.

\subsection{Accuracy of the INT4 Kernel}
\label{sec:supp_kernel_acc}

The accuracy in \cref*{tab:imagenet} is evaluated with fake quantization, \ie, the quantization of weights and activations is simulated in floating point.
To verify that our kernel executes the same quantized models, we export the W4A4 checkpoints of LS-ViT, APHQ-ViT, FIMA-Q, and QDrop + Ours on the seven ViTs, and evaluate the 28 exported models with the INT4 kernel on the 50,000 ImageNet validation images.
In the exported models, the integer weight codes are packed into INT4, $\boldsymbol{r}$ is folded into LayerNorm for the QKV and FC1 layers and multiplied by the input activations in the quantization kernel for the projection and FC2 layers, and the learned static per-token activation scales $a_t$ are directly loaded without runtime computation.

As shown in \cref{tab:supp_kernel_acc}, the Top-1 accuracy of the kernel differs from that of the fake-quantized models by $-0.15$ to $+0.21$\% across the 28 models, and by $-0.02$ to $+0.06$\% on average for each framework, which verifies that the kernel preserves the accuracy of the fake-quantized models.
The small differences arise since the intermediate activations outside INT-GEMM, \eg, the outputs of LayerNorm and dequantization, are stored and processed in FP16 in the kernel but in FP32 in the fake-quantized models, so that a few activations close to the rounding thresholds may be quantized to adjacent integers.

\end{document}